\documentclass[letterpaper, 10 pt, conference]{ieeeconf}  

\IEEEoverridecommandlockouts                              

\usepackage{xcolor}\usepackage{pict2e} \DeclareRobustCommand{\PoseAdaptLogo}{{\fontfamily{phv}\selectfont\bfseries\itshape\textcolor[HTML]{172D31}{Pose}\textcolor[HTML]{148678}{Adapt}}\kern.06em\raisebox{.32em}{\setlength{\unitlength}{.45pt}\begin{picture}(26,25)\linethickness{.55pt}\color[HTML]{148678}\put(13,7){\line(0,1){14}}\put(13,7){\line(2,-1){12.522}}\put(13,7){\line(-2,-1){12.522}}\put(13,7){\circle*{2.4}}\put(13,21){\circle*{2.1}}\put(25.522,.739){\color[HTML]{DB8455}\circle*{2.1}}\put(.478,.739){\color[HTML]{6897BF}\circle*{2.1}}\end{picture}}}
\definecolor{lightblue}{rgb}{0.12,0.49,0.85}

\usepackage{cite}
\usepackage{amsmath}
\usepackage{multirow}
\usepackage{amssymb}
\usepackage{graphicx}
\usepackage{booktabs}
\usepackage{cuted}
\makeatletter
\let\NAT@parse\undefined
\makeatother

\usepackage[
    colorlinks=true,
    linkcolor=lightblue,
    anchorcolor=black,
    citecolor=lightblue
]{hyperref}

\title{\LARGE \bf
\PoseAdaptLogo: Pose-Conditioned Action Policy Learning with\\Test-Time Adaptation for Robotic Manipulation}

\author{Jian Liu, Shujuan Chen, Jian Xiao, Junyao Song, Yuchang Zhu, and Na Zhao$^{*}$
\thanks{Jian Liu and Na Zhao are with the IMPL Lab, SUTD, Singapore. $^{*}$Corresponding author. (e-mail: jianliu@hnu.edu.cn, na\_zhao@sutd.edu.sg)}
\thanks{Shujuan Chen, Jian Xiao, Junyao Song, and Yuchang Zhu are with the NERC-RVC, Hunan University, China.}
}

\begin{document}

\maketitle
\thispagestyle{empty}
\pagestyle{empty}

\begingroup
\vspace{-\stripsep}
\begin{strip}
\centering
\vspace{-5.75em}
\includegraphics[width=\linewidth]{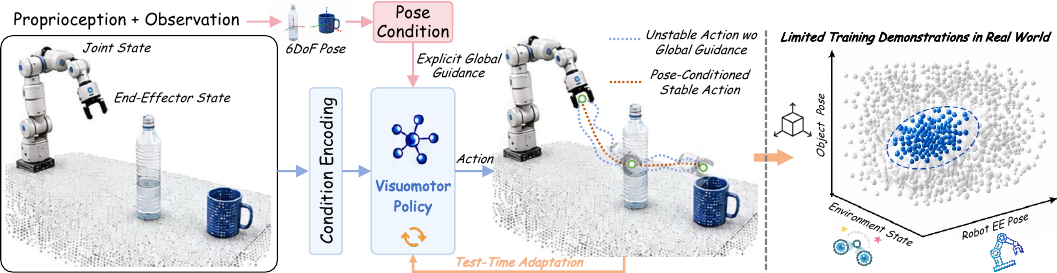}
\vspace{-1.35em}
\refstepcounter{figure}
\makeatletter
\@makecaption{\fnum@figure}{\textit{PoseAdapt} (taking the Pour Water in Mug task as an example) jointly conditions the visuomotor policy on robot proprioception and observed point cloud, while incorporating the estimated 6DoF object pose as an explicit global guidance signal to stabilize action generation globally. To mitigate the scarcity of real-world demonstrations, \textit{PoseAdapt} further performs test-time adaptation to improve policy robustness under distribution shifts.}
\makeatother
\label{Fig1}
\vspace{-0.6em}
\end{strip}
\endgroup

\begin{abstract}

Imitation learning has shown strong potential for robotic manipulation, yet its deployment remains limited by insufficient geometric guidance and poor robustness to distribution shifts. Existing 3D visuomotor policies typically generate action chunks directly from the current scene point cloud, without an explicit manipulation-relevant condition that captures the global geometric relationship between the robot and target objects. Consequently, locally plausible predictions may lead to globally unstable action trajectories. Moreover, collecting real-world demonstrations is costly, and the resulting training data often cover only a narrow range of robot-object configurations, causing substantial performance degradation under out-of-distribution evaluation. To address these limitations, we propose a pose-conditioned visuomotor policy with test-time adaptation. Our framework first estimates object-centric 6DoF poses as a sparse yet critical geometric representation, which are then injected into the visuomotor policy as explicit conditions, providing task-relevant guidance on where to manipulate and promoting geometry-aware action generation. During deployment, we further adapt the policy online through test-time optimization, enabling it to accommodate unseen robot-object configurations and environmental variations. Extensive benchmark tests and real-world robotic manipulation demonstrate improved accuracy and robustness during action generation. \href{https://cnjianliu.github.io/PoseAdapt/}{\textcolor[HTML]{148678}{Project Page}}.

\end{abstract}

\section{INTRODUCTION}\label{sec:intro}
Imitation learning (IL) has become a widely adopted paradigm for robotic manipulation, enabling the learning of visuomotor policies directly from demonstrations~\cite{brohan2022rt-1, zitkovich2023rt-2, zhao2023ACT, wang2024rise, team2024octo, xia2025cage}. Recent diffusion-based visuomotor policies further improve action generation by modeling action distributions and predicting temporally coherent action chunks~\cite{chi2025DP, su2025MBA, ze2024DP3}. In particular, 3D diffusion policies leverage point cloud observations to capture scene geometry and have achieved strong performance across a variety of manipulation tasks~\cite{ze2024DP3, su2025densepolicy, PF-DAG}. However, their generalization to unseen robot-object distributions remains limited, which restricts their deployment in real-world environments.

We identify two fundamental causes of the above limitation: 1) existing 3D visuomotor policies typically predict the next \(n\)-step action chunk directly from the current scene point cloud. Although point clouds provide rich spatial information, the manipulation-relevant geometry is represented only implicitly. The policy must therefore infer both \textit{where} and \textit{how} \textit{to manipulate} from demonstrations alone, without an explicit geometric condition describing the global relationship between the robot and the target object. As a result, an action chunk may be locally plausible under the current observation while still deviating from a globally stable trajectory, as illustrated in Fig. \ref{Fig1}. 2) real-world demonstrations are costly to collect and usually cover only a narrow subset of object poses, robot states, and environmental conditions. Policies trained on such sparse data often overfit to the demonstrated robot-object distribution and suffer performance degradation under out-of-distribution evaluation, as shown in Fig. \ref{Fig1}.

In this paper, our first insight is that robust manipulation benefits from a sparse yet manipulation-critical geometric anchor. An object-centric 6DoF pose explicitly encodes the position and orientation of the manipulation target, directly characterizing \textit{where the robot should act} \cite{liu2026survey, sinref6d}. Compared with raw point cloud features, such a representation exposes the robot-object geometry in a compact and task-relevant form, reducing the burden on the policy to recover this structure implicitly from limited demonstrations. Conditioning action generation on object pose can therefore guide the visuomotor policy toward geometrically stable trajectories rather than merely locally plausible motions.

Nevertheless, explicit geometric conditioning alone cannot fully resolve the distribution mismatch between training and deployment. Even with an informative pose representation, unseen robot-object configurations and environmental variations may still produce observations outside the training distribution. This motivates our second insight: a visuomotor policy should not remain fixed after offline training, but should adapt to the target distribution encountered during deployment. Test-time adaptation provides a natural mechanism for this purpose, allowing the policy to refine its representation and action generation using test observations without requiring additional demonstrations.

Overall, pose conditioning and test-time adaptation are complementary: the former provides a stable geometric reference for action generation, while the latter compensates for residual shifts that cannot be covered by limited training data. Motivated by these insights, we propose \textit{PoseAdapt}, a \textit{pose-conditioned} visuomotor policy with \textit{test-time adaptation} for generalizable robotic manipulation. \textit{PoseAdapt} first estimates the object-centric 6DoF pose of the manipulation target, which is then encoded and injected into the visuomotor policy as an explicit conditioning signal, jointly with the current scene observation, to guide geometry-aware action generation. During deployment, we further adapt the policy online through test-time optimization, enabling it to accommodate unseen robot-object distributions and environmental variations. In this way, \textit{PoseAdapt} combines an explicit answer to \textit{where to manipulate} with an adaptive mechanism for determining \textit{how to manipulate} under distribution shift. Our main contributions are summarized as follows:
\begin{itemize}
    \item We introduce object-centric 6DoF poses as sparse yet critical geometric conditions for visuomotor policy, providing explicit guidance on \textit{where to manipulate} and promoting globally consistent action generation.

    \item We develop a test-time adaptation mechanism that enables the visuomotor policy to adjust online to unseen robot-object distributions and environmental variations.

    \item We validate \textit{PoseAdapt} through extensive experiments on simulation benchmark and real-world robotic platform, showing improved manipulation success and robustness under limited demonstrations.
\end{itemize}

\begin{figure*}[t!]
\centering
\includegraphics[width=\textwidth]{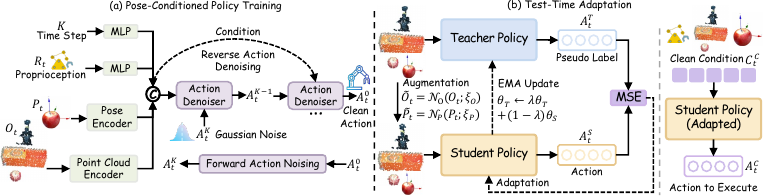}
\vspace{-1.75em}
\caption{Overall workflow of the proposed \emph{PoseAdapt} (taking the Apple Placement task as an example), which includes two parts: (a) pose-conditioned policy training and (b) test-time adaptation.
}
\label{Fig2}
\vspace{-1.25em}
\end{figure*}

\section{RELATED WORK}
We review related robotic manipulation approaches, focusing on VLA-based and imitation learning-based methods.

\subsection{VLA-Based Methods}
Benefiting from the significant success of vision-language models (VLMs) \cite{achiam2023gpt, touvron2023llama, bai2023qwen, Steiner2024PaliGemma2A}, recent studies have increasingly explored transferring their rich semantic knowledge and generalization capability to robotic manipulation \cite{Li2024CogACTAF, Team2025GeminiRB, Nvidia2025GR00TNA, Zhao2025CoTVLAVC, Cheang2025GR3TR, Cen2025WorldVLATA, Zhang2025DreamVLAAV, Shi2025MemoryVLAPM}. Representative vision-language-action (VLA) models, such as OpenVLA \cite{kim2024openvla}, $\pi_0$ \cite{black2024pi_0}, and $\pi_{0.5}$ \cite{black2025pi_05}, typically build upon large-scale pretrained VLMs and further post-train them to directly predict low-level robotic actions. Meanwhile, Open X-Embodiment/RT-X \cite{vuong2023open} and Octo \cite{team2024octo} improve cross-task and cross-embodiment generalization by pretraining on large and heterogeneous collections of real-world robot data.

Despite their promising generalization ability \cite{Wen2025DexVLAVM, liu2025rdt1B, Luo2025BeingH0VP}, VLA models typically require large-scale training data, computationally intensive post-training, and additional fine-tuning for new tasks. Their high training and deployment costs limit their practicality in resource-constrained settings, particularly when only limited real-world demonstrations are available \cite{xu2025vlasurvey, kawaharazuka2025vlasurvey, firoozi2025vlasurvey}.

\subsection{Imitation Learning-Based Methods}
In contrast to VLA models that depend on large-scale models and massive robot training data, imitation learning provides a more lightweight paradigm for learning manipulation policies directly from task demonstrations \cite{zhao2023ACT, wang2024rise, xia2025cage, su2025densepolicy, Yan2025ManiFlowAG, Zhang2024FlowPolicyEF, Chisari2024LearningRM, Pearce2023ImitatingHB, Reuss2023GoalConditionedIL, Xian2023ChainedDiffuserUT}. Diffusion Policy \cite{chi2025DP} models action generation as a conditional denoising process, but does not utilize spatial information. To address this limitation, 3D Diffusion Policy (DP3) \cite{ze2024DP3} incorporates compact 3D representations from sparse point clouds, substantially improving spatial generalization, while 3D Diffuser Actor \cite{Ke20243DDA} combines action generation with explicit 3D scene representations, further improving generalization. However, under limited demonstrations, these methods still require the policy to implicitly infer manipulation-relevant object geometry from observations, increasing the learning burden.

Recent studies therefore directly exploit manipulation-relevant information in different ways\cite{Sun2025ExploringPI, Vitiello2023OneShotIL, Simeonov2023ShelvingSH, Chen2026RoTriDiffAS, Zhang2026MOPAM, Fu2025CordViPCV}.
MBA \cite{su2025MBA} first diffuses future object-pose sequences and uses them as conditions for subsequent action generation, while SPOT \cite{hsu2025spot} similarly adopts object-centric SE(3) pose trajectories as an intermediate representation for manipulation.
These methods primarily use pose to describe the desired future motion of the object before generating robot actions. In addition, there are some other approaches use object pose for digital twin-based point cloud augmentation \cite{Liu2026TwinDP3V3}, geometry-constrained diffusion at test time \cite{li2025adpro}, or guided test-time policy refinement \cite{Lin2026ReGuideFT}. In contrast, \emph{PoseAdapt} directly encodes the current estimated target 6DoF pose as an explicit condition of the visuomotor policy, jointly with scene observations and robot proprioception, providing a compact global geometric reference for action generation.

\section{WORKFLOW OF POSEADAPT}\label{sec:method}
\noindent\textbf{Overview.}
At control step $t$, the policy receives a scene observation $O_t$, robot proprioception $R_t$, and the object-centric 6DoF pose $P_t$ of the manipulation target. $O_t$ is the point cloud within the predefined robot workspace. Given these inputs, the policy predicts an action chunk $A_t=\{a_t,\ldots,a_{t+H-1}\}$ over a horizon of $H$ steps. Our objective is to learn the conditional action distribution $\pi_\theta(A_t\mid O_t, R_t, P_t)$ from demonstrations, while exposing the target geometry explicitly rather than requiring the policy to recover it solely from the point cloud. The pose is treated as a geometric condition rather than a complete specification of the desired contact or motion; task-specific manipulation behavior remains learned from the demonstrations.

As illustrated in Fig.~\ref{Fig2}, \textit{PoseAdapt} comprises a training stage and a test stage. During the training stage, modality-specific encoders map the scene observation, robot proprioception, target pose, and time step to a joint condition for action diffusion. During the test stage, the trained policy initializes teacher and student policies. The teacher predicts an action chunk from the original inputs, while the student receives noise-perturbed point clouds and object poses. A consistency loss between the two action chunks updates the student before control, and the teacher tracks the updated student through an exponential moving average (EMA).

\subsection{Pose-Conditioned Visuomotor Policy Generation}\label{sec:pose_condition}
One central design of \textit{PoseAdapt} is to condition action generation on the target pose without converting that pose into a hand-crafted control command \cite{Diff9D, Liu_2026_NeurIPS}. As shown in Fig.~\ref{Fig2}, we use four modality-specific encoders, denoted by $E_O$, $E_R$, $E_P$, and $E_k$ to encode the workspace point cloud, robot proprioception, target pose, and diffusion time step $k\in\{1,\ldots,K\}$, respectively. The resulting features are concatenated into a joint condition:
\begin{equation}
\begin{aligned}
F_t^{O} &= E_O(O_t),\quad F_t^{R}=E_R(R_t),\quad F_t^{P}=E_P(P_t),\\
F_t^{k} &= E_k(k_t),\quad C_t=\operatorname{Concat}\left(F_t^{O},F_t^{R},F_t^{P},F_t^{k}\right).
\end{aligned}
\label{eq:joint_condition}
\end{equation}
All encoders are learnable multilayer perceptrons. Unlike a direct pose-error controller, $P_t$ conditions the action distribution rather than defining a one-to-one pose-to-action mapping. We train the conditional visuomotor policy on demonstrated action chunks. Let $A_t^{0}$ denote a clean action chunk, a forward diffusion process perturbs $A_t^{0}$ with Gaussian noise $\epsilon\sim\mathcal{N}(0,I)$ as:
\begin{equation}
A_t^{k}=\sqrt{\bar{\alpha}_k}A_t^{0}+\sqrt{1-\bar{\alpha}_k}\epsilon,
\label{eq:action_forward}
\end{equation}
where $\bar{\alpha}_k$ is determined by the noise schedule. Given the noisy action chunk and joint condition, the denoising network predicts the injected noise as:
\begin{equation}
\hat{\epsilon}=\epsilon_\theta\left(A_t^{k},C_t\right).
\label{eq:action_denoising}
\end{equation}
The policy parameters are optimized with the standard noise prediction objective:
\begin{equation}
\mathcal{L}_{\mathrm{diff}}=
\mathbb{E}_{A_t^{0},k,\epsilon}
\left[\left\|\epsilon-\hat{\epsilon}\right\|_2^2\right].
\label{eq:diffusion_loss}
\end{equation}
This objective makes pose conditioning part of every denoising step, so the predicted trajectory is generated jointly from the current scene, robot state, and target geometry. During the test stage, reverse diffusion starts from an initial Gaussian variable $Z_t$ and produces an action chunk through a conditional generation operator:
\begin{equation}
A_t=\mathcal{G}_{\theta}\left(C_t,Z_t\right).
\label{eq:action_generation}
\end{equation}
The robot executes the first several actions in $A_t$ and then acquires a new observation for the next control step. This receding-horizon execution retains the action generation capability of visuomotor policies while repeatedly grounding each prediction in the latest object pose and scene geometry.

\subsection{Simulation and Real-World Training Setting}\label{sec:training_setting}
The training procedure is identical for benchmark datasets and real-world demonstrations. Given a set of synchronized demonstration trajectories, we construct:
\begin{equation}
\mathcal{D}=\left\{\left(O_t^{i},R_t^{i},P_t^{i},A_t^{i,0}\right)\right\}_{i,t},
\label{eq:training_set}
\end{equation}
where $i$ indexes demonstrations, and $A_t^{i,0}$ contains the action at $t$ and its successors over the prediction horizon, aligned with $O_t^i$, $R_t^i$, and $P_t^i$. All samples use the conditioning in Eq.~\ref{eq:joint_condition} and the loss in Eq.~\ref{eq:diffusion_loss}. Data sources differ only in tuple acquisition; the same encoders, denoising network, supervision, and objective are used. For the simulation benchmarks, expert demonstrations include all needed inputs are generated using scripted policies for MetaWorld \cite{Metaworld} and a PPO-based expert policy for DexArt \cite{bao2023dexart}.

For real-world setting, we use the 6DoF PiPER robotic arm equipped with a gripper. A fixed third-person Intel RealSense L515 RGB-D camera observes the manipulation area and provides the scene point cloud. Training demonstrations are collected by executing the target task while synchronously recording workspace point clouds, robot states, and actions. The initial position and orientation of the target object are varied across demonstrations. For each observation, we use FoundationPose \cite{foundationpose} to track $P_t$, so training uses estimated rather than manually annotated poses. The streams are time-aligned and segmented into action chunks, ensuring that $P_t$ describes the target configuration from which $A_t^{0}$ begins. At each sampling step, points outside a predefined robot workspace are filtered by distance to suppress irrelevant background geometry, and the remaining workspace point cloud forms $O_t$. This sensing arrangement matches the information supplied to the policy during inference. The resulting tuples instantiate Eq.~\ref{eq:training_set}, and both benchmark and real robot demonstrations use the same noise prediction objective.

This protocol separates geometric guidance from action supervision. The point cloud retains the observed workspace geometry, the proprioceptive state specifies the current robot configuration, and the predicted 6DoF pose provides an explicit target reference. Meanwhile, the demonstrated action chunk remains the only supervision for policy learning. Pose estimation is therefore not optimized as part of the visuomotor policy loss; its output is consumed as an additional condition that reduces the amount of task-relevant geometry the visuomotor policy must infer implicitly.

\subsection{Test-Time Visuomotor Policy Adaptation}\label{sec:test_time_adaptation}
Although pose conditioning exposes the target geometry, a policy trained from limited demonstrations can still encounter shifted robot-object configurations or scene observations during the test stage. \textit{PoseAdapt} therefore adapts the visuomotor policy directly from the current test inputs, without requiring additional demonstrations or ground-truth actions. Let $\theta$ denote the parameters learned in the training stage. At the beginning of the test stage, we initialize a teacher policy and a student policy with the same parameters:
\begin{equation}
\theta_T^{0}=\theta_S^{0}=\theta.
\label{eq:teacher_student_init}
\end{equation}
The teacher produces a stable action pseudo-label from the unperturbed inputs, while the student preserves this prediction under controlled perturbations of the point cloud and pose inputs. Specifically, the teacher receives the original workspace $O_t$, $R_t$, and $P_t$. For the student, we construct an augmented view by adding noise to the observed point cloud and to the pose representation as:
\begin{equation}
\widetilde{O}_t=\mathcal{N}_{O}(O_t;\xi_O),\qquad
\widetilde{P}_t=\mathcal{N}_{P}(P_t;\xi_P),
\label{eq:test_perturbation}
\end{equation}
where $\mathcal{N}_{O}(\cdot;\xi_O)$ and $\mathcal{N}_{P}(\cdot;\xi_P)$ denote the configured perturbation functions for the point cloud and pose representation, respectively, with $\xi_O$ and $\xi_P$ specifying the corresponding perturbation parameters. Note that $R_t$ remains unchanged, ensuring that both branches correspond to the same underlying physical robot state. The two resulting conditioning vectors are consequently defined as follows:
\begin{equation}
\begin{split}
C_t^{T}&=\operatorname{Concat}\left(E_O^{T}(O_t),E_R^{T}(R_t),E_P^{T}(P_t),E_k^{T}(k_t)\right),\\
C_t^{S}&=\operatorname{Concat}\left(E_O^{S}(\widetilde{O}_t),E_R^{S}(R_t),E_P^{S}(\widetilde{P}_t),E_k^{S}(k_t)\right),
\end{split}
\label{eq:teacher_student_condition}
\end{equation}
where the superscripts identify the encoder in each policy branch. These perturbations expose the student to local test variations while the unperturbed teacher provides the reference. Thus, the consistency targets observation and pose sensitivity without changing the represented robot state.

Since independently sampled initial noise could dominate differences between teacher and student outputs, we use the same initial Gaussian variable $Z_t$ for both reverse processes:
\begin{equation}
A_t^{T}=\mathcal{G}_{\theta_T}\left(C_t^{T},Z_t\right),\qquad
A_t^{S}=\mathcal{G}_{\theta_S}\left(C_t^{S},Z_t\right),
\label{eq:teacher_student_actions}
\end{equation}
where $A_t^{T}$ serves as the pseudo-label, and $A_t^{S}$ is the prediction to be adapted, as illustrated in Fig.~\ref{Fig2}. Sharing $Z_t$ suppresses action differences caused by diffusion sampling, making the consistency signal primarily reflect the point cloud and pose perturbations. We map both chunks into the action-normalized space using $\mathcal{N}_A(\cdot)$ and minimize:
\begin{equation}
\mathcal{L}_{\mathrm{con}}=
\operatorname{MSE}\!\left(
\mathcal{N}_A(A_t^{S}), \mathcal{N}_A(A_t^{T})\right).
\label{eq:consistency_loss}
\end{equation}
Not that the teacher remains fixed to provide a stable target from the original inputs, whereas $\mathcal{L}_{\mathrm{con}}$ updates student parameters for local consistency adaptation. After that, we discard the perturbation and feed the original inputs to the adapted student. Specifically, we first encode the clean condition $C_t^{C}$, after which an initial Gaussian variable $Z_t'$ is used to generate the control chunk as follows:
\begin{equation}
\begin{aligned}
C_t^{C}&=\operatorname{Concat}\left(E_O^{S}(O_t),E_R^{S}(R_t),E_P^{S}(P_t),E_k^{S}(k_t)\right),\\
&\hspace{2cm} A_t^{C}=\mathcal{G}_{\theta_S}\left(C_t^{C},Z_t'\right).
\end{aligned}
\label{eq:control_action}
\end{equation}
The robot executes the actions in $A_t^{C}$ and then reacquires the workspace point cloud, proprioception, and target pose for the next control step. Accordingly, one test-stage control cycle follows a fixed order: construct the original and perturbed conditions, match teacher and student action chunks, update the student, regenerate the action chunk from the original inputs, and execute actions and refresh the inputs. The teacher parameters are then updated from the adapted student using EMA as follows:
\begin{equation}
\theta_T\leftarrow\lambda\theta_T+(1-\lambda)\theta_S,
\label{eq:ema_update}
\end{equation}
where $\lambda$ is the smoothing coefficient. EMA reduces the influence of a single student update and allows the teacher to track the adapted policy gradually. Teacher prediction, student adaptation, action generation and execution, and EMA updating are repeated at successive test steps until the manipulation task is completed. In this way, the test stage uses only the current robot sensory inputs and the policy consistency signal to compensate for residual shifts not covered by the training demonstrations.

\begin{table*}[t!]
\centering
\small
\caption{Comparison on the 50 tasks across all Easy, Medium, Hard, and Very Hard difficulty levels of \emph{MetaWorld} \cite{Metaworld}.}
\renewcommand\arraystretch{1.1}
\resizebox{\textwidth}{!}{%
\begin{tabular}{lccccccc}
\toprule[1.25pt]
\multicolumn{8}{c}{\textbf{MetaWorld (Easy)}}\\
\midrule
Method $\backslash$ Task &
Button Press &
Button Press Topdown &
Button Press Topdown Wall &
Button Press Wall &
Coffee Button &
Dial Turn &
Door Close \\
\midrule
Diffusion Policy \cite{chi2025DP} &
99$\pm$1 &
98$\pm$1 &
96$\pm$3 &
97$\pm$3 &
99$\pm$1 &
63$\pm$10 &
100$\pm$0 \\
DP3 \cite{ze2024DP3} &
100$\pm$0 &
100$\pm$0 &
99$\pm$2 &
99$\pm$1 &
100$\pm$0 &
66$\pm$1 &
100$\pm$0 \\
MBA \cite{su2025MBA}  &
100$\pm$0 &
100$\pm$0 &
100$\pm$0 &
100$\pm$0 &
100$\pm$0 &
85$\pm$4 &
100$\pm$0 \\
PF-DAG \cite{PF-DAG}  &
100$\pm$0 &
100$\pm$0 &
100$\pm$0 &
100$\pm$0 &
100$\pm$0 &
55$\pm$10 &
100$\pm$0 \\
\emph{PoseAdapt} (ours) &
100$\pm$0 &
100$\pm$0 &
100$\pm$0 &
100$\pm$0 &
100$\pm$0 &
99$\pm$1 &
100$\pm$0 \\
\end{tabular}
}
\renewcommand\arraystretch{1.1}
\resizebox{\textwidth}{!}{%
\begin{tabular}{lccccccccc}
\toprule
\multicolumn{10}{c}{\textbf{MetaWorld (Easy)}}\\
\midrule
Method $\backslash$ Task &
Door Lock &
Door Open &
Door Unlock &
Drawer Close &
Drawer Open &
Faucet Close &
Faucet Open &
Handle Press &
Handle Pull \\
\midrule
Diffusion Policy \cite{chi2025DP} &
86$\pm$8 &
98$\pm$3 &
98$\pm$3 &
100$\pm$0 &
93$\pm$3 &
100$\pm$0 &
100$\pm$0 &
81$\pm$4 &
27$\pm$22 \\
DP3 \cite{ze2024DP3} &
98$\pm$2 &
99$\pm$1 &
100$\pm$0 &
100$\pm$0 &
100$\pm$0 &
100$\pm$0 &
100$\pm$0 &
100$\pm$0 &
53$\pm$11 \\
MBA \cite{su2025MBA}  &
99$\pm$1 &
100$\pm$0 &
100$\pm$0 &
100$\pm$0 &
100$\pm$0 &
100$\pm$0 &
100$\pm$0 &
100$\pm$0 &
45$\pm$2 \\
PF-DAG \cite{PF-DAG}  &
94$\pm$6 &
100$\pm$0 &
100$\pm$0 &
100$\pm$0 &
100$\pm$0 &
100$\pm$0 &
100$\pm$0 &
100$\pm$0 &
55$\pm$5 \\
\emph{PoseAdapt} (ours) &
100$\pm$0 &
100$\pm$0 &
100$\pm$0 &
100$\pm$0 &
100$\pm$0 &
100$\pm$0 &
100$\pm$0 &
100$\pm$0 &
89$\pm$4 \\
\end{tabular}
}
\renewcommand\arraystretch{1.1}
\resizebox{\textwidth}{!}{%
\begin{tabular}{lcccccccc}
\toprule
\multicolumn{9}{c}{\textbf{MetaWorld (Easy)}}\\
\midrule
Method $\backslash$ Task &
Handle Press Side &
Handle Pull Side &
Lever Pull &
Plate Slide &
Plate Slide Back &
Plate Slide Back Side &
Plate Slide Side &
Reach \\
\midrule
Diffusion Policy \cite{chi2025DP} &
100$\pm$0 &
23$\pm$17 &
49$\pm$5 &
83$\pm$4 &
99$\pm$0 &
100$\pm$0 &
100$\pm$0 &
18$\pm$2 \\
DP3 \cite{ze2024DP3} &
100$\pm$0 &
85$\pm$3 &
79$\pm$8 &
100$\pm$1 &
99$\pm$0 &
100$\pm$0 &
100$\pm$0 &
24$\pm$1 \\
MBA \cite{su2025MBA}  &
100$\pm$0 &
71$\pm$4 &
81$\pm$6 &
100$\pm$0 &
100$\pm$0 &
100$\pm$0 &
100$\pm$0 &
32$\pm$5 \\
PF-DAG \cite{PF-DAG}  &
100$\pm$0 &
77$\pm$4 &
80$\pm$6 &
100$\pm$0 &
100$\pm$0 &
100$\pm$0 &
100$\pm$0 &
29$\pm$5 \\
\emph{PoseAdapt} (ours) &
100$\pm$0 &
79$\pm$5 &
79$\pm$2 &
100$\pm$0 &
100$\pm$0 &
100$\pm$0 &
100$\pm$0 &
29$\pm$2 \\
\end{tabular}
}
\renewcommand\arraystretch{1.1}
\resizebox{\textwidth}{!}{%
\begin{tabular}{lccccccccc}
\toprule
\multicolumn{6}{c}{\textbf{MetaWorld (Easy)}} &
\multicolumn{3}{c}{\textbf{MetaWorld (Medium)}}\\
\cmidrule(lr){2-5}
\cmidrule(lr){6-10}
Method $\backslash$ Task &
Reach Wall &
Window Close &
Window Open &
Peg Unplug Side &
Basketball &
Bin Picking &
Box Close &
Coffee Pull &
Coffee Push \\
\midrule
Diffusion Policy \cite{chi2025DP} &
59$\pm$7 &
100$\pm$0 &
100$\pm$0 &
74$\pm$3 &
85$\pm$6 &
15$\pm$4 &
30$\pm$5 &
34$\pm$7 &
67$\pm$4 \\
DP3 \cite{ze2024DP3} &
68$\pm$3 &
100$\pm$0 &
100$\pm$0 &
75$\pm$5 &
98$\pm$2 &
34$\pm$30 &
42$\pm$3 &
87$\pm$3 &
94$\pm$3 \\
MBA \cite{su2025MBA}  &
63$\pm$4 &
100$\pm$0 &
97$\pm$2 &
84$\pm$3 &
100$\pm$0 &
54$\pm$23 &
56$\pm$2 &
98$\pm$1 &
93$\pm$2 \\
PF-DAG \cite{PF-DAG}  &
71$\pm$3 &
100$\pm$0 &
100$\pm$0 &
74$\pm$6 &
98$\pm$2 &
30$\pm$15 &
70$\pm$5 &
89$\pm$5 &
95$\pm$3 \\
\emph{PoseAdapt} (ours) &
69$\pm$2 &
100$\pm$0 &
97$\pm$3 &
88$\pm$3 &
100$\pm$0 &
96$\pm$4 &
82$\pm$3 &
98$\pm$3 &
99$\pm$2 \\
\end{tabular}
}
\renewcommand\arraystretch{1.1}
\resizebox{\textwidth}{!}{%
\begin{tabular}{lcccccccccc}
\toprule
\multicolumn{8}{c}{\textbf{MetaWorld (Medium)}} &
\multicolumn{2}{c}{\textbf{MetaWorld (Hard)}}\\
\cmidrule(lr){2-7}
\cmidrule(lr){8-11}
Method $\backslash$ Task &
Hammer &
Peg Insert Side &
Push Wall &
Soccer &
Sweep &
Sweep Into &
Assembly &
Hand Insert &
Pick Out of Hole &
Pick Place \\
\midrule
Diffusion Policy \cite{chi2025DP} &
15$\pm$6 &
34$\pm$7 &
20$\pm$3 &
14$\pm$4 &
18$\pm$8 &
10$\pm$4 &
15$\pm$1 &
9$\pm$2 &
0$\pm$0 &
0$\pm$0 \\
DP3 \cite{ze2024DP3} &
76$\pm$4 &
69$\pm$7 &
49$\pm$8 &
18$\pm$3 &
96$\pm$3 &
15$\pm$5 &
99$\pm$1 &
14$\pm$4 &
14$\pm$9 &
12$\pm$4 \\
MBA \cite{su2025MBA}  &
98$\pm$2 &
75$\pm$5 &
94$\pm$3 &
27$\pm$3 &
99$\pm$1 &
34$\pm$25 &
100$\pm$0 &
10$\pm$1 &
40$\pm$2 &
0$\pm$0 \\
PF-DAG \cite{PF-DAG}  &
100$\pm$0 &
71$\pm$1 &
69$\pm$2 &
34$\pm$3 &
92$\pm$5 &
48$\pm$2 &
98$\pm$2 &
21$\pm$4 &
29$\pm$5 &
69$\pm$2 \\
\emph{PoseAdapt} (ours) &
100$\pm$0 &
81$\pm$4 &
91$\pm$3 &
44$\pm$3 &
96$\pm$3 &
52$\pm$1 &
99$\pm$1 &
63$\pm$4 &
47$\pm$8 &
70$\pm$5\\
\toprule
\end{tabular}
}
\renewcommand\arraystretch{0.9}
\tiny
\resizebox{\textwidth}{!}{%
\begin{tabular}{lccccccc|c}
\multicolumn{1}{c}{} &
\multicolumn{2}{c}{\textbf{MetaWorld (Hard)}} &
\multicolumn{5}{c|}{\textbf{MetaWorld (Very Hard)}} &
\multirow{2}{*}{\raisebox{-1.5ex}{\textbf{Average}}} \\
\cmidrule(lr){2-3}
\cmidrule(lr){4-8}
Method $\backslash$ Task &
Push &
Push Back &
Shelf Place &
Disassemble &
Stick Pull &
Stick Push &
Pick Place Wall &\\
\midrule
Diffusion Policy \cite{chi2025DP} &
30$\pm$3 &
0$\pm$0 &
11$\pm$3 &
43$\pm$7 &
11$\pm$2 &
63$\pm$3 &
5$\pm$1 &
57.4 \\
DP3 \cite{ze2024DP3} &
51$\pm$3 &
0$\pm$0 &
17$\pm$10 &
69$\pm$4 &
27$\pm$8 &
97$\pm$4 &
35$\pm$8 &
73.1 \\
MBA \cite{su2025MBA}  &
67$\pm$4 &
0$\pm$0 &
73$\pm$1 &
98$\pm$1 &
65$\pm$5 &
100$\pm$0 &
98$\pm$1 &
80.7 \\
PF-DAG \cite{PF-DAG}  &
75$\pm$2 &
6$\pm$5 &
52$\pm$8 &
77$\pm$7 &
59$\pm$6 &
100$\pm$0 &
82$\pm$6 &
80.0 \\
\emph{PoseAdapt} (ours) &
86$\pm$1 &
0$\pm$0 &
53$\pm$9 &
68$\pm$5 &
77$\pm$3 &
100$\pm$0 &
95$\pm$2 &
86.5 \\
\bottomrule
\end{tabular}%
}
\label{tab:metaworld}
\vspace{-1.5em}
\end{table*}

\section{EXPERIMENTS}
\subsection{Benchmarks and Implementation Details}\label{Benchmarks and Implementation Details}
\noindent\textbf{Datasets:}
We follow previous methods \cite{chi2025DP, ze2024DP3} to use the MetaWorld and DexArt benchmarks \cite{Metaworld, bao2023dexart} for evaluation. MetaWorld \cite{Metaworld} is a MuJoCo-based \cite{todorov2012mujoco} benchmark for robotic manipulation, covering a wide range of tasks with both rigid and articulated objects; following prior work, these tasks are grouped into four difficulty levels: easy, medium, hard, and very hard. DexArt \cite{bao2023dexart} is a SAPIEN-based \cite{xiang2020sapien} benchmark for category-level dexterous manipulation, where an Allegro robot interacts with articulated objects and is evaluated for generalization across different object instances. For a fair comparison, we keep all training and evaluation settings identical to DP3 \cite{ze2024DP3}.

\noindent\textbf{Metrics:}
We adopt the task success rate as the primary evaluation metric. Following the protocol in DP3 \cite{ze2024DP3}, all experiments are conducted with three random seeds (0, 1, and 2). For each seed, the policy is evaluated on 20 episodes every 200 training epochs, and the average of the five highest success rates is taken as the performance for that seed. We report the mean and standard deviation across the three seeds as the final result. Moreover, we test each task 20 times in the real world and use the number of successes as the metric.

\begin{table*}[t!]
\centering
\renewcommand\arraystretch{0.9}
\tiny
\caption{Comparison on the \emph{DexArt} benchmark \cite{bao2023dexart} and 5 real-world robotic tasks.}
\resizebox{\textwidth}{!}{%
\begin{tabular}{lcccc|ccccc}
\toprule
\multicolumn{1}{c}{} &
\multicolumn{4}{c}{\textbf{DexArt} \cite{bao2023dexart}} &
\multicolumn{5}{|c}{\textbf{Real-World Robotic Tasks}}\\
\cmidrule(lr){2-5}
\cmidrule(lr){6-10}
Method $\backslash$ Task &
Laptop &
Faucet &
Toilet &
Bucket &
Apple Placement &
Pour Water in Mug &
Duck Docking &
Water Flower &
Peg-in-Hole Assembly \\
\midrule
Diffusion Policy \cite{chi2025DP} &
69$\pm$4 &
23$\pm$8 &
58$\pm$2 &
28$\pm$3 &
10 / 20 &
6 / 20 &
2 / 20 &
5 / 20 &
0 / 20 \\
DP3 \cite{ze2024DP3} &
79$\pm$3 &
32$\pm$3 &
70$\pm$6 &
30$\pm$4 &
15 / 20 &
10 / 20 &
4 / 20 &
7 / 20 &
1 / 20 \\
\emph{PoseAdapt} (ours) &
82$\pm$2 &
39$\pm$4 &
73$\pm$2 &
32$\pm$1 &
19 / 20 &
17 / 20 &
10 / 20 &
15 / 20 &
4 / 20 \\
\bottomrule
\end{tabular}%
}
\label{DexArt}
\end{table*}

\begin{figure*}[t!]
\vspace{-0.75em}
\centering
\includegraphics[width=\linewidth]{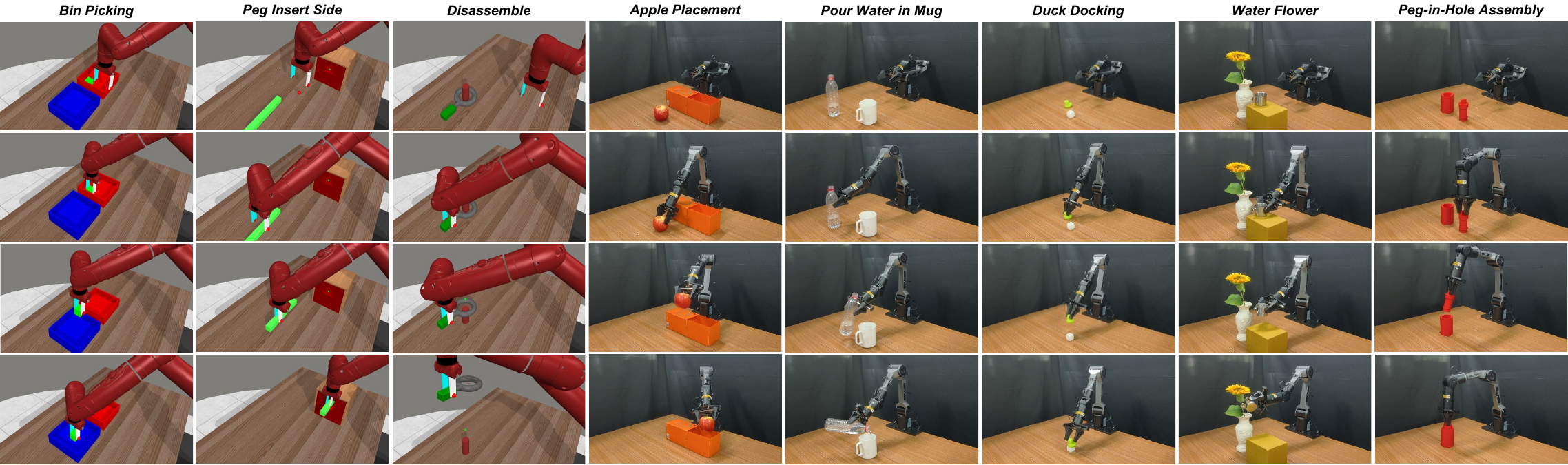}
\vspace{-2em}
\caption{Qualitative results on representative \emph{MetaWorld} \cite{Metaworld} tasks and five real-world robotic manipulation tasks, with each column showing the temporal progression of the corresponding task from top to bottom. Please see the supplementary video for our real-world demos.}
\label{Fig3}
\vspace{-1em}
\end{figure*}

\noindent\textbf{Implementation Details:}
For simulation benchmark training, we use 10 demonstrations per task for MetaWorld \cite{Metaworld} and 100 demonstrations per task for DexArt \cite{bao2023dexart}. For the real-world manipulation experiments, we collect 30 expert demonstrations for each task through teleoperation. 
For the student policy, we augment the point cloud by adding zero-mean Gaussian jitter with a standard deviation of 0.002 to the XYZ coordinates, randomly replacing 25\% of the points with the first point, and shuffling the point order. For the object pose, we add temporally shared zero-mean Gaussian noise with a standard deviation of 0.01 to the translation components, with each perturbation clipped to $[-0.03,0.03]$.
For tasks involving multiple interaction objects, the input object pose is switched according to the gripper state, with the pose of the next interaction object provided once the gripper transitions to the closed state. For the EMA teacher policy update, the smoothing coefficient is set to 0.99.
All computations are conducted using a single NVIDIA 4090 GPU with an Intel Xeon Gold 6138 CPU.

\subsection{Comparisons with State-of-the-Art Methods}
Tables~\ref{tab:metaworld} and~\ref{DexArt} compare \textit{PoseAdapt} with prior visuomotor policies \cite{chi2025DP, ze2024DP3, su2025MBA, PF-DAG} in simulation and on a physical robot. We report the complete method here and isolate pose conditioning and TTA in Sec. \ref{Ablation Studies and Discussions}.
All methods follow the same benchmark protocol. The resulting differences therefore measure the benefit of the proposed conditioning and TTA mechanisms under matched data and evaluation settings.

\subsubsection{MetaWorld and DexArt Benchmarks}
On MetaWorld, \textit{PoseAdapt} achieves the highest average success rate across all 50 tasks, as shown in Table \ref{tab:metaworld}. Most easy tasks were saturated, while larger gains appeared on challenging, unsaturated tasks (e.g., Bin Pickng and Hand Insert) that require precise target-relative localization and alignment. Explicit pose conditioning directly exposes this global relationship and anchors the generated trajectory to the current object configuration. The point cloud simultaneously preserves local scene and contact geometry. Their joint representation therefore supports both global action planning and local manipulation, reducing the burden of recovering the robot-object relationship solely from limited demonstrations.

The similar results extend to all four tasks on DexArt, as shown in Table~\ref{DexArt}. DexArt evaluates an Allegro hand on unseen instances from articulated object categories, introducing variations in object appearance and geometry. The consistent improvement demonstrates that the pose condition generalizes beyond individual task instances. Results across MetaWorld and DexArt establish its effectiveness across distinct embodiments, object categories, and interaction types.

\subsubsection{Real-World Robotic Manipulation}
The physical robot results more clearly reveal the complementarity of the two components. As reported in Table~\ref{DexArt}, \textit{PoseAdapt} improves success across all five tasks, covering placement, pouring, docking, watering, and assembly. These experiments use only 30 demonstrations per task, with FoundationPose \cite{foundationpose} provides pose tracking without manual annotation. The gains verify that pose conditioning remains informative across different tasks and scenarios. They also show that TTA strengthens policy robustness when deployment observations differ from the limited training distribution. Figure~\ref{Fig3} presents coherent temporal execution across all five interaction tasks, confirming that the complete method transfers from simulation to physical manipulation. These rollouts complement the endpoint success metric by visualizing coordinated progress through the intermediate stages of each task.

\begin{table*}[t!]
\centering
\renewcommand\arraystretch{1}
\tiny
\caption{Ablation studies of the main components in \emph{PoseAdapt}.}
\resizebox{\textwidth}{!}{%
\begin{tabular}{lcc|ccccc}
\toprule
\multicolumn{1}{c}{} &
\multicolumn{2}{c}{\textbf{Simulation Tasks}} &
\multicolumn{5}{|c}{\textbf{Real-World Robotic Tasks}}\\
\cmidrule(lr){2-3}
\cmidrule(lr){4-8}
Method $\backslash$ Task &
MetaWorld \cite{Metaworld} &
DexArt \cite{bao2023dexart} &
Apple Placement &
Pour Water in Mug &
Duck Docking &
Water Flower &
Peg-in-Hole Assembly \\
\midrule
\emph{PoseAdapt} wo Pose &
72.3 & 
52.5 & 
14 / 20 &
10 / 20 &
4 / 20 &
8 / 20 &
1 / 20 \\
\emph{PoseAdapt} wo TTA &
85.7 &
54.8 &
18 / 20 &
15 / 20 &
8 / 20 &
12 / 20 &
4 / 20 \\
\emph{PoseAdapt} (ours) &
86.5 &
56.5 &
19 / 20 &
17 / 20 &
10 / 20 &
15 / 20 &
4 / 20 \\
\bottomrule
\end{tabular}%
}
\vspace{-1.5em}
\label{ablation1}
\end{table*}

\subsection{Ablation Studies and Discussions}\label{Ablation Studies and Discussions}

\noindent \textbf{Pose Condition:}
Removing the pose condition degraded performance on both simulation benchmarks and every real-world task, as shown in Table~\ref{ablation1}. The substantial change on MetaWorld and physical tasks demonstrates that point cloud features alone do not reliably encode the global target configuration. Conditioning each denoising step on object pose supplies this missing geometric anchor. The DexArt results further show that pose works jointly with instance-level point cloud geometry during dexterous interaction. This ablation directly validates pose-conditioned action generation as the primary source of improvement.

\begin{figure}[t!]
\centering
\includegraphics[width=0.98\linewidth]{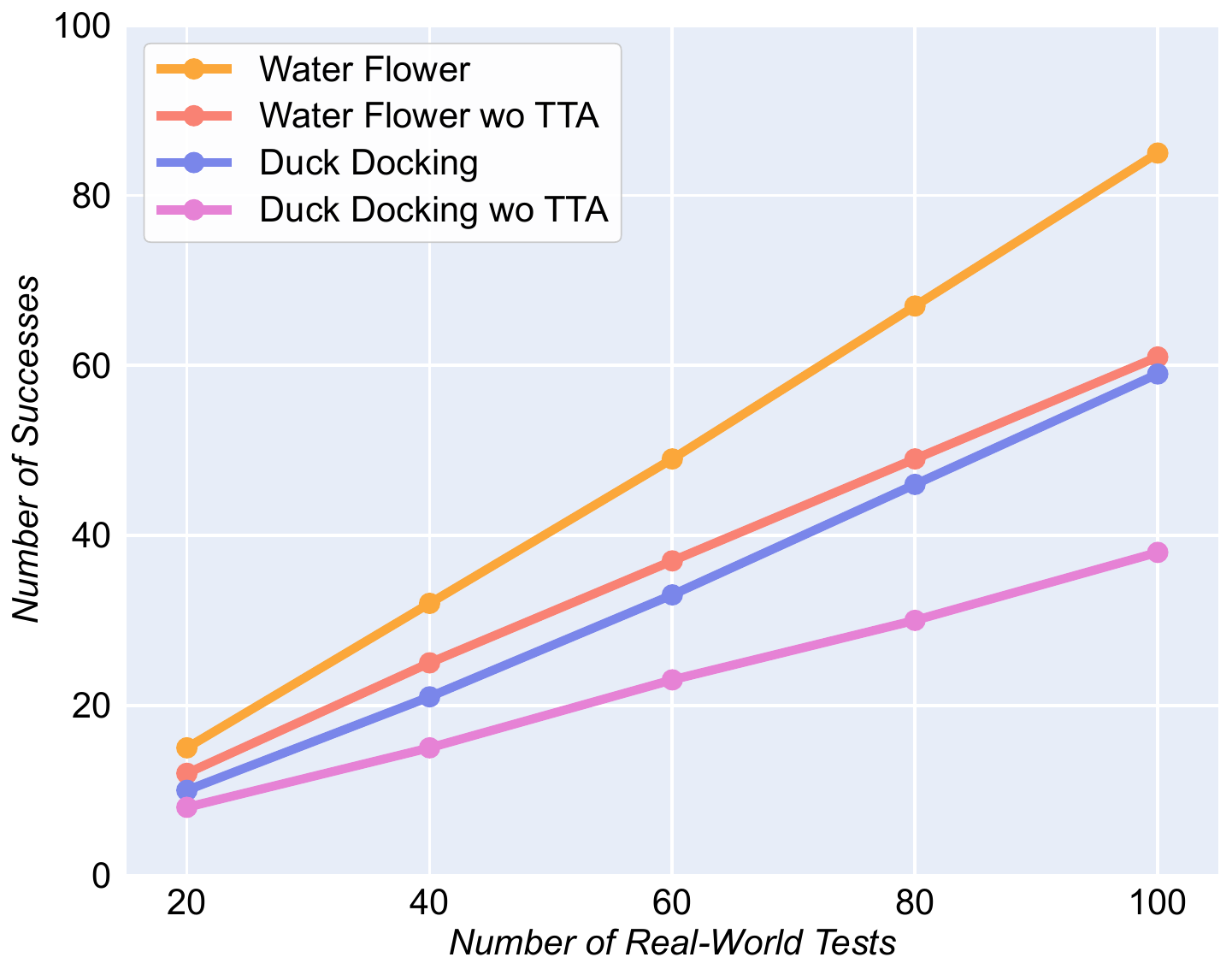}
\vspace{-1em}
\caption{Extended 100-test ablation on two real-world tasks. TTA provides larger performance gains as test-time data accumulate, highlighting its effectiveness for continuous adaptation in real-world manipulation.}
\label{Fig4}
\vspace{-1em}
\end{figure}

\noindent \textbf{Test-Time Adaptation:}
As shown in Table~\ref{ablation1}, TTA improves four real-world tasks and maintained performance on the fifth, while producing smaller gains under matched simulation conditions. This contrast directly reflects its function. The offline policy already covers the simulation distribution, whereas physical deployment introduces camera noise, pose estimation error, and unseen robot-object configurations. Teacher-student consistency adapts the policy to these variations using only current observations. Beyond the standard 20-trial evaluation, Fig.~\ref{Fig4} extends Water Flower and Duck Docking to 100 real-world tests. to study the impact of increasing test-time data on TTA. The performance gap consistently widens as more real-world tests become available, indicating that TTA benefits from the continual accumulation of test-time observations. Since the model parameters are progressively updated during inference, additional interactions provide further opportunities to adapt to real-world distribution shifts. This property is particularly advantageous for robot manipulation, where large-scale real-world demonstrations are expensive to collect. Rather than requiring additional annotated demonstrations, TTA turns test-time interactions themselves into a source of adaptation, enabling progressively improved real-world performance.

The above two ablations exhibit different performance patterns that match their intended functions. Pose conditioning improves both benchmark learning and physical execution, while TTA contributes most strongly under real deployment shift. This separation demonstrates that the modules are complementary, and explains why their combination produces the strongest overall policy.

\section{CONCLUSIONS}\label{Conclusion}
This paper presented \textit{PoseAdapt}, a pose-conditioned visuomotor policy with test-time adaptation for robotic manipulation under limited demonstrations. The estimated object poses condition every denoising step, providing an explicit geometric anchor for action generation. At test time, teacher-student consistency under point cloud and pose perturbations adapts the policy without additional demonstrations or ground-truth actions. Extensive experiments on MetaWorld, DexArt, and real-world tasks show that pose condition provides primary improvement, while test-time adaptation yields complementary gains, particularly in physical deployment.


\bibliographystyle{IEEEtran}
\bibliography{reference}

\end{document}